\documentclass{sbc2023}%

\usepackage{graphicx}
\usepackage[utf8]{inputenc}
\usepackage[misc,geometry]{ifsym} 
\usepackage{fontspec}
\usepackage{academicons}
\usepackage{color}
\usepackage{hyperref} 
\usepackage{aas_macros}
\usepackage[bottom]{footmisc}
\usepackage{supertabular}
\usepackage{afterpage}
\usepackage{url}
\usepackage{pifont}
\usepackage{multicol}
\usepackage{multirow}

\setcitestyle{square}

\definecolor{orcidlogo}{rgb}{0.37,0.48,0.13}
\definecolor{unilogo}{rgb}{0.16, 0.26, 0.58}
\definecolor{maillogo}{rgb}{0.58, 0.16, 0.26}
\definecolor{darkblue}{rgb}{0.0,0.0,0.0}
\hypersetup{colorlinks,breaklinks,
            linkcolor=darkblue,urlcolor=darkblue,
            anchorcolor=darkblue,citecolor=darkblue}

\jid{JBCS}
\jtitle{Journal of the Brazilian Computer Society, 2026, 29:1, }
\doi{10.5753/jbcs.2026.XXXXXX}
\copyrightstatement{This work is licensed under a Creative Commons Attribution 4.0 International License}
\jyear{2023}

\title[Beyond Face Replacement: Advancing Virtual Humans for Facial De-Identification]{Beyond Face Replacement: Advancing Virtual Humans for Facial De-Identification}

\author[Knob et al. 2026]{
\affil{\textbf{Paulo Ricardo Knob}~\href{https://orcid.org/0000-0002-0668-0356}{\textcolor{orcidlogo}{\aiOrcid}}~~[~\textbf{PUCRS}~|\href{mailto:paulo.knob@edu.pucrs.br}{~\textbf{\textit{paulo.knob@edu.pucrs.br}}}~]}

\affil{\textbf{Gabriel Ferri Schneider}~\href{https://orcid.org/0009-0000-7428-5377}{\textcolor{orcidlogo}{\aiOrcid}}~~[~\textbf{PUCRS}~|\href{mailto: gabriel.ferri@edu.pucrs.br}{~\textbf{\textit{gabriel.ferri@edu.pucrs.br}}}~]}

\affil{\textbf{Rubens Halbig Montanha}~\href{https://orcid.org/0009-0005-0854-1279}{\textcolor{orcidlogo}{\aiOrcid}}~~[~\textbf{PUCRS}~|\href{mailto:rubens.montanha@edu.pucrs.br}{~\textbf{\textit{rubens.montanha@edu.pucrs.br}}}~]}

\affil{\textbf{Vitor Miguel Peres}~\href{https://orcid.org/0000-0002-5746-0927}{\textcolor{orcidlogo}{\aiOrcid}}~~[~\textbf{PUCRS}~|\href{mailto:vitor.peres@edu.pucrs.br}{~\textbf{\textit{vitor.peres@edu.pucrs.br}}}~]}

\affil{\textbf{Soraia Raupp Musse}~\href{https://orcid.org/0000-0002-3278-217X}{\textcolor{orcidlogo}{\aiOrcid}}~~[~\textbf{PUCRS}~|\href{mailto:soraia.musse@pucrs.br}{~\textbf{\textit{soraia.musse@pucrs.br}}}~]}

}

\begin{document}

\begin{frontmatter}
\maketitle

\begin{mail}
Polytechnic School, Pontifical Catholic University of Rio Grande do Sul, Av. Ipiranga, 6681, Partenon, Porto Alegre, RS, 90619-900, Brazil. 
\end{mail}

\begin{dates}
\small{\textbf{Received:} DD Month YYYY~~~$\bullet$~~~\textbf{Accepted:} DD Month YYYY~~~$\bullet$~~~\textbf{Published:} DD Month YYYY}
\end{dates}

\begin{abstract}
\textbf{Abstract}
\noindent 
In an era where digital imagery is ubiquitously captured, shared, and analyzed, safeguarding personal privacy has become an increasingly critical concern.
Face de-identification methods aim to preserve facial features which are useful for computer vision tasks, while also protecting individual privacy of people present in the image. Several methods aim to completely anonymize the identity of the person present in the image, while others aim to preserve facial features in the anonymization process. In this work, we tackle the second approach by extending a previous work that replaces original facial images with realistic 3D virtual human representations. By persisting those virtual faces and using them as identity representatives, we enable face recognition without storing real biometric data. In our experiments, we show that even modified virtual faces consistently match their real counterparts with high accuracy. Additionally, we use two image comparing metrics to show that virtual humans can, indeed, be a viable option for identity-preserving face anonymization. Finally, we make the dataset of virtual faces available, so other researchers in the area can use them in their own work.
\end{abstract}



\end{frontmatter}

\section{Introduction}
\label{sec:introduction}

The recent use of Neutral Networks has improved the performance of many tasks, including the area of computer vision with the employment of Convolutional Layers in Deep Learning methods~\citep{deng2018arcface}.
The growing availability of images, especially driven by the increasing use of cameras and the rapid development of Artificial Intelligence methods,
has enabled the automatic identification in innumerable situations, supporting daily activities at home, in educational spaces, and in the workplace. 
The training of these models was made possible by the huge quantity of data available online nowadays, raising concerns related to personal privacy~\citep{beduschi2024synthetic}. One type of personal data is facial images, which can be employed for facial identification tasks.
 


More recently, governments around the world also started to have concerns about how companies were dealing with individuals' personal data and privacy, and the ethical use of this information. These concerns have resulted in some regulations, such as the General Data Protection Regulation (GDPR)\footnote{https://gdpr-info.eu/} in Europe, the California Consumer Privacy Act (CCPA)\footnote{https://oag.ca.gov/privacy/ccpa} in the United States, and the General Personal Data Protection Law (LGPD)\footnote{https://www.planalto.gov.br/ccivil\_03/\_ato2015-2018/2018/lei/l13709.htm} in Brazil, revealing new perspectives of how personal information should be used. Within this context, face de-identification~\citep{orekondy2018connecting,brkic2017know,hasan2017cartooning} has emerged as an important research topic, including studies that aim to 
completely anonymize facial characteristics of an image, as well as
removing features of images that allow a human to recognize the individual, while maintaining the characteristics used by models for the recognition task.

Techniques for face de-identification have progressed from traditional image-processing methods, such as blurring and pixelation, to advanced strategies grounded in machine learning and deep generative models. Among these, adversarial autoencoders leverage the strengths of autoencoders and generative adversarial networks (GANs) to learn latent representations capable of producing realistic yet de-identified facial imagery. An example is the Conditional Identity Anonymization Generative Adversarial Network (CIAGAN), an image anonymization model proposed by \cite{maximov2020ciagan}. The main goal of their work is to remove the identifying characteristics of faces and/or bodies present in the images or videos, to be consumed by tasks of computer vision, such as tracking. Despite these advances, striking an optimal balance among de-identification performance, visual fidelity, and the preservation of non-identifying features, remains a substantial challenge.

In this work, we extend the pipeline proposed by \cite{knob2025replacing}, where the authors proposed a facial de-identification approach using virtual humans instead of real photos. Compared to the former work, we also used another facial dataset, namely FEI~\citep{de2006captura}, which was used to generate virtual representatives. Additionally, besides the face recognition tool already used (Adam\footnote{\href{https://github.com/ageitgey/face_recognition}{GitHub: Face Recognition}}), other two face recognition tools were also employed, namely InsightFace~\citep{ren2023pbidr,guo2021sample,gecer2021ostec,an_2022_pfc_cvpr,an_2021_pfc_iccvw,deng2020subcenter,Deng2020CVPR,guo2018stacked,deng2018menpo,deng2018arcface}, and DeepFace~\citep{serengil2024lightface}. We calculate structural and perceptual metrics, showing that virtual humans can be used as people's digital representatives. Moreover, we make the dataset of virtual faces available for other researchers in the area.

\section{Related Work}
\label{sec:related}

This section presents some work on the face de-identification problem and the methods used in the literature to address it. Most traditional techniques for face de-identification include blurring, mosaicing, masking, pixelation, and replacement of the face or a given object~\citep{kumawat2022privacy,ahmad2023person,liu2022privacy,ravi2024review,zhao2025visual}. Although useful, these methods have several drawbacks.~\cite{jiang2023dartblur} point that such methods can introduce artifacts in the images, which might compromise the performance of downstream tasks.~\cite{meden2023face} highlight several drawbacks and challenges of existing methods, including the lack of protection of potentially important contextual information of the face, loss of image naturalness and facial diversity, and a lack of flexibility in the level of privacy protection ensured. The authors then proceed to propose a method that utilizes a generative model, multiple auxiliary classification models, and constraints to guide the de-identification process. The framework was validated with four different datasets, and their results were encouraging, as it was able to protect identities and, at the same time, preserve utility of data.

In order to improve the quality of the results of such techniques, new methods were proposed, both at software and hardware level. Most commonly, a software level approach is used; however,~\cite{lopez2024privacy} chose to follow a different approach, tackling the de-identification problem at the hardware level. The authors discuss the vulnerabilities of software-level solutions for face de-identification, including sniffing attacks. To mitigate those adversarial attacks, the authors propose a hardware-level solution for face de-identification, combining optics learning with a generative model. They present two key advantages of their method: Hardware-Level Security and High-Quality Face Generation.

At software level, Generative Adversarial Networks (GAN) have been largely used to generate new faces, based on configurable parameters. As commented by~\cite{lopez2024privacy}, GAN based methods are able to provide a better trade-off between privacy and utility. There are several works in the literature~\citep{barattin2023attribute,cao2021personalized,hukkelaas2019deepprivacy,wang2021infoscrub,wen2023divide} using this approach. For instance, a model proposed by~\cite{more2024privacy} is able to find the faces, in both images and videos, using object detection and tracking. Once the faces are found, a generative adversarial network (GAN) is used to anonymize them.~\cite{zhang2024rbgan} proposed a model called Realistic-Generation and Balanced-Utility GAN (RBGAN), which aimed to tackle two challenges: first, to generate realistic images; second, to find a balance between privacy protection and data utility. Their model was able to generate de-identified facial images, realistic enough to closely
resemble real-life faces, which were hard to detect.

It is important to note that face de-identification methods might have different approaches, depending on the desired goal. There are methods which aim to completely anonymize the person's face, where not even other people, nor computational face recognition methods, are able to make an accurate identification. RBGAN~\citep{zhang2024rbgan} and CIAGAN~\citep{maximov2020ciagan} are examples of this approach. On the other hand, there are methods which aim to preserve the person's identity while, at the same time, anonymizing their face. 
In this case, other people are not able to identify the face, but face recognition algorithms are still able to. The work of~\cite{wang2024key} proposes a framework for identity-preserving face anonymization, where the new generated faces have the same head posture and facial expression as the original face. An authentication module allows obtaining the original identity of the person, without needing to expose its face.~\cite{li2021identity} use facial attributes obfuscation to achieve identity-preserving face anonymization. Their framework is divided in two parts: an identity-aware region discovery module, which finds the identity-independent attributes of a person's face, and an identity-aware face confusion module, which is responsible for generating the new faces.

~\cite{knob2025replacing} introduced a different strategy for identity-preserving face anonymization. Instead of storing the original real-face images, high-fidelity 3D virtual human faces were generated and stored, serving as identity representatives in facial recognition systems. The results achieved by their work suggest that virtual humans could be used in facial recognition tasks, even if the person represented by it could not be recognized by other people. In this work, we extend their method with a new dataset, as well as other face recognition algorithms. We also use two metrics for images comparison, namely LPIPS and SSIM, to assess the differences between real and virtual faces. Finally, we make our virtual faces' dataset available for further use.

\section{Proposed Method}
\label{sec:method} 

\begin{figure*}[!htb]
  \centering
  \includegraphics[width=0.75\textwidth]{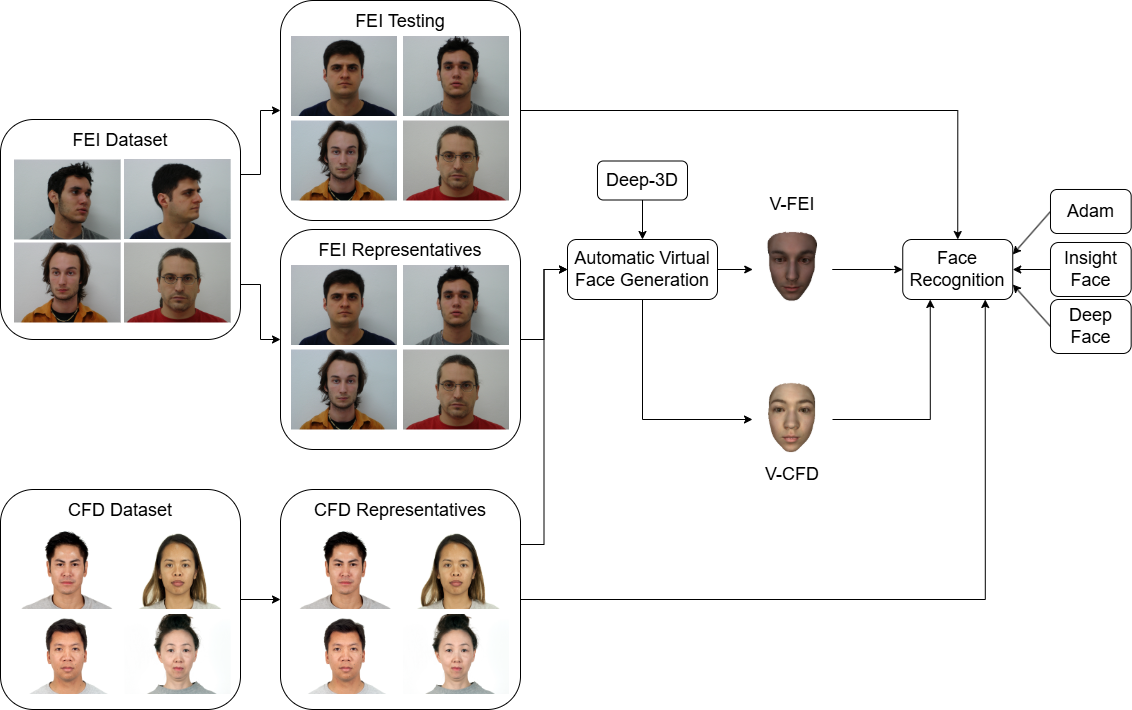}
  \caption{Overview of our method. Besides using CFD Dataset, as it was done in the work of~\cite{knob2025replacing}, we included FEI dataset. Representatives (i.e., FEI Representatives and CFD Representatives) are the faces chosen, from each dataset, to be virtualized. From the FEI dataset, we also created the FEI Testing, which are the remaining images from the dataset, after removing the ones in FEI Representatives. After generating the virtual faces, we feed three face recognition tools, namely Adam, InsightFace, and DeepFace, and check if they are able to correctly identify the virtual faces.}
  \label{fig:overview-model}
\end{figure*}

Figure~\ref{fig:overview-model} presents an overview of our method. Before being able to generate virtual faces of people, we need to have real photos of them. As presented in Figure~\ref{fig:overview-model}, we use the same dataset used in the work of~\cite{knob2025replacing}, namely the Chicago Face Database (CFD)~\citep{ma2015chicago,ma2021chicago,lakshmi2021india}, while we also introduce the FEI Face Database~\citep{de2006captura}. For CFD, a selection of images from the original datasets is made, resulting in CFD Representatives. 
In its turn, the FEI Dataset is divided into two parts: FEI Representatives (one image of each individual) and FEI Testing (the remaining images). Both Representatives are used to generate virtual faces through Deep-3D, generating V-FEI and V-CFD. Finally, the virtual faces (V-FEI and V-CFD) are compared with real faces (FEI Testing and CFD Representatives) using face recognition tools, namely Adam, InsightFace, and DeepFace. More details are provided in the next sections.

\subsection{Datasets}
\label{sec:methodDatasets}

Concerning CFD, following the work of~\cite{knob2025replacing}, we used the original Chicago Face Database (CFD)~\citep{ma2015chicago}, together with two extensions: the Multiracial expansion (CFD-MR)~\citep{ma2021chicago} and the India Face Set (CFD-INDIA)~\citep{lakshmi2021india}. The main CFD includes 597 images of individuals displaying neutral expressions, as well as an additional subset with varied facial expressions (e.g., happy, angry), resulting in a total of 1,205 images. The dataset features male and female participants from the United States who self-identify as Asian, Black, Latino, or White. The CFD-MR extension adds 88 neutral-expression images of individuals who self-reported multiracial ancestry, while the CFD-INDIA extension contains 142 neutral-expression images of participants from India. From this dataset of 1,435 images, we select the same 770 images as chosen by~\cite{knob2025replacing},
which comprise CFD Representatives and are used to both generate virtual faces and test the face recognition tools.

In its turn, FEI is a Brazilian face database comprised by a collection of facial images acquired between June 2005 and March 2006, at the Artificial Intelligence Laboratory of FEI, Brazil. It is composed of 2800 images, taken in a controlled environment, from 200 individuals, 14 images for each of them. Individuals are equally divided in gender (i.e., 100 male, 100 female), and the images are colored and taken against a white background. From the 2800 images of this dataset, 
we select one image from each individual, with a neutral expression and frontal orientation, totaling 200 images and comprising FEI Representatives,
which is used to generate virtual faces. The remaining 2600 images comprise FEI Testing and are used to test the face recognition tools.

We transform each image from both Representatives (i.e., CFD Representative and FEI Representative) into their respective virtual face. To do so, we employed Deep-3D, proposed by~\cite{deng2019accurate}, which is an automatic 3D face reconstruction method based on a convolutional neural network (CNN) trained using weakly supervised learning. Moreover, the method is capable of reconstructing a 3D facial model from a single input image. Using this method, we generated the respective 970 virtual faces from our selection (i.e., 770 from CFD 
Representatives, 200 from FEI Representatives), building two datasets of virtual faces: V-CFD and V-FEI. We made all 970 virtual faces available at Google Drive\footnote{\href{https://drive.google.com/file/d/1zjnuFpRoOMnpN2QBmPeUjXHIgXUU2g2b/view?usp=sharing}{CFD and FEI virtual faces}} for future research.
We then proceeded to use both datasets in the facial recognition process, as detailed in the following sections.

\subsection{Face Recognition}
\label{sec:methodFaceReco}

In this step, we apply face recognition tools to both real and virtual face images. In this work, we chose to use three different tools: Adam (as already used by~\cite{knob2025replacing}), InsightFace, and DeepFace. The first one, Adam, is based on the method proposed by Adam Geitgey\footnote{\href{https://github.com/ageitgey/face_recognition}{GitHub: Face Recognition}}, which is able to identify a face while only having a single image as reference. The model is trained with deep learning approaches to learn discriminative facial representations, which are then used to compute a similarity score between two faces.
This score is expressed as a distance value ranging from 0\% (identical images) to 100\% (maximally different images), where smaller distances correspond to greater similarity. The central premise is that, in a dataset containing multiple identities (e.g., \textit{X, Y, Z}), an image of individual \textit{X} should exhibit the smallest distance to other images of the same individual. This approach supports two primary operations: (1) face recognition, in which a query image is compared against a reference set using a default distance threshold of 0.7 (values above this threshold indicate that the face is not identified); and (2) retrieval of the top N closest matches, regardless of any predefined threshold. Similarly with what was done by~\cite{knob2025replacing}, in this study, we employ the second strategy, fixing N = 3 for all experiments.

Another chosen face recognition tool is InsightFace~\citep{ren2023pbidr,guo2021sample,gecer2021ostec,an_2022_pfc_cvpr,an_2021_pfc_iccvw,deng2020subcenter,Deng2020CVPR,guo2018stacked,deng2018menpo,deng2018arcface}, which is a state-of-the-art framework for face analysis that leverages deep convolutional neural networks trained with large-scale face datasets. This tool extracts highly discriminative facial embeddings from input images, which are subsequently compared using a cosine similarity metric to measure similarity between two faces.
Higher similarity scores indicate greater facial similarity. In our experiments, face recognition is performed by comparing facial embeddings and retrieving the top N (N = 3) most similar faces for each query image, similar with the procedure adopted for Adam. Among the available models inside InsightFace, we chose to work with bufallo\_l, as it is used as the default model and has a high recognition accuracy, as stated by the authors. One important note about this tool is that, in our tests, it had problems in finding the face of people in the images with virtual faces. To mitigate this problem, and assuming that all of our images have a face on it, we reduced the confidence threshold of this face detection task to 0.05 (i.e., 5\%).

Finally, DeepFace~\citep{serengil2024lightface} employs a deep neural network trained on a large-scale dataset of facial images and operates on a near-frontal facial representation obtained through a 3D face alignment process. From each input image, the network extracts a compact facial feature representation, which is then compared using a cosine similarity metric to evaluate similarity between two faces. As 
with InsightFace, higher similarity scores indicate greater facial similarity, and we also retrieve the top N (N = 3) most similar faces for each query image. Among the available models inside DeepFace, we chose to work with ArcFace, 
since it is listed by the authors as one of which performed the better for face recognition tasks.







\section{Experiments and Results}
\label{sec:results}

In this section, we present the experiments conducted in this work, as well as its respective results. Sections~\ref{sec:resultsVCFD} and~\ref{sec:resultsVFEI} presents the results for CFD and FEI databases, respectively, while Section~\ref{sec:resultsCFD-FEI} does the same for both datasets altogether. Finally, Section~\ref{sec:resultsMetrics} shows the results for the calculated metrics.

\subsection{V-CFD}
\label{sec:resultsVCFD}

This experiment follows a similar approach with what was done by~\cite{knob2025replacing}. By using CFD Representatives and V-CFD, we try to identify real faces from the former, using the virtual faces from the latter. Besides using the results achieved with Adam, as reported by~\cite{knob2025replacing}, we also employed DeepFace and InsightFace, as commented in Section~\ref{sec:methodFaceReco}. Consistent with the design of the face recognition approach, a real face image $R_x$, corresponding to individual $X$, is considered correctly identified if, among all available virtual faces $V$, the smallest computed distance is associated with the virtual face $V_x$ of the same individual.
As described in Section~\ref{sec:methodFaceReco}, we retrieve the three highest similar values produced by the recognition algorithms and assign the identity of the real face to the virtual image yielding the maximum similarity.

Table~\ref{tab:resultCFD} presents the results of this experiment with, from top to bottom, Adam, DeepFace, and InsightFace. For this database, the recognition task was not ran for Adam, so the results for this face recognition tool are the same as reported by~\cite{knob2025replacing}, 
where the real individual was correctly identified (as the top match) in approximately 95\% of the images, whereas only four subjects (0.52\%) were not retrieved within the top-3 closest matches. For DeepFace, the real individual was correctly identified (as the top match) in approximately 93\% of the images, whereas 21 subjects (2.72\%) were not found within the top-3 closest matches. Finally, for InsightFace, the real individual was correctly identified (as the top match) in approximately 91\% of the images, whereas 55 subjects (7.14\%) were not found within the top-3 closest matches. Concerning DeepFace and InsightFace, it is important to notice that some virtual faces were not found by the face recognition tools, which means it should not be expected that those people are being identified. For DeepFace, 3 faces were not found, while 47 were not found by InsightFace. If we remove those faces from the test, InsightFace correctly identifies (as the top match) approximately 97.37\% of the images, while DeepFace remains almost the same with 93.48\%.


\begin{table}[htb]
\centering
\footnotesize
\begin{tabular}{|p{0.15\linewidth}|p{0.1\linewidth}|p{0.1\linewidth}|p{0.1\linewidth}|p{0.09\linewidth}|p{0.16\linewidth}|}
\hline
\textbf{} & \textbf{Images} & \textbf{First} & \textbf{Second} & \textbf{Third} & \textbf{No Top 3} \\ \hline

\multicolumn{6}{|c|}{\textbf{Adam}} \\
\hline

Total & 770 & 736 & 24 & 6 & 4 \\ \hline

Percentage & 100\% & 95.58\% & 3.12\% & 0.78\% & 0.52\% \\ \hline

\hline
\hline

\multicolumn{6}{|c|}{\textbf{DeepFace}} \\
\hline

Total & 770 & 717 & 25 & 7 & 21 \\ \hline

Percentage & 100\% & 93.11\% & 3.24\% & 0.9\% & 2.72\% \\ \hline

\hline
\hline

\multicolumn{6}{|c|}{\textbf{InsightFace}} \\
\hline

Total & 770 & 704 & 8 & 3 & 55 \\ \hline

Percentage & 100\% & 91.42\% & 1.03\% & 0.38\% & 7.14\% \\ \hline

\end{tabular}

\caption{Results from the face recognition for CFD, using Adam, DeepFace, and InsightFace, respectively, from top to bottom. For Adam, the real person was correctly identified (as the first occurrence) in approximately 95\% of the images, while only 4 people could not be identified within the Top 3 best distances. For DeepFace, the real person was correctly identified in approximately 93\% of the images, while 21 people could not be identified within the Top 3 best distances. Finally, for InsightFace, the real person was correctly identified in approximately 91\% of the images, while 55 people could not be identified within the Top 3 best distances.}
\label{tab:resultCFD}
\end{table}



\subsection{V-FEI}
\label{sec:resultsVFEI}

This experiment follows the same approach described in Section~\ref{sec:resultsVCFD}, only changing the dataset used (instead of CFD, using FEI). Therefore, by using FEI Testing and V-FEI, we try to identify real faces from the former,
using the virtual faces from the latter. Table~\ref{tab:resultFEI} presents the results achieved by this experiment. For Adam, the real individual was correctly identified (as the top match) in approximately 85\% of the images, whereas 116 subjects (4.46\%) were not found within the top-3 closest matches. For DeepFace, the real individual was correctly identified (as the top match) in approximately 64\% of the images, whereas 301 subjects (11.57\%) were not found within the top-3 closest matches. Finally, for InsightFace, the real individual was correctly identified (as the top match) in approximately 97\% of the images, whereas 45 subjects (1.73\%) were not found within the top-3 closest matches. Similarly with the previous experiment, it is important to note that some virtual faces were not found by the face recognition tools, 
especially those with sideways-facing people or low illumination.
For Adam, 172 faces were not found, while 476 faces were not found for DeepFace, and 21 for InsightFace. If we remove those faces from the test, Adam correctly identifies (as the top match) approximately 91\% of the images, while DeepFace score raises to approximately 78\% and InsightFace remains almost the same (97.94\%).

\begin{table}[htb]
\centering
\footnotesize
\begin{tabular}{|p{0.15\linewidth}|p{0.1\linewidth}|p{0.1\linewidth}|p{0.1\linewidth}|p{0.09\linewidth}|p{0.16\linewidth}|}
\hline
\textbf{} & \textbf{Images} & \textbf{First} & \textbf{Second} & \textbf{Third} & \textbf{No Top 3} \\ \hline

\multicolumn{6}{|c|}{\textbf{Adam}} \\
\hline

Total & 2600 & 2208 & 77 & 27 & 116 \\ \hline

Percentage & 100\% & 84.92\% & 2.96\% & 1.03\% & 4.46\% \\ \hline

\hline
\hline

\multicolumn{6}{|c|}{\textbf{DeepFace}} \\
\hline

Total & 2600 & 1655 & 134 & 36 & 301 \\ \hline

Percentage & 100\% & 64.03\% & 5.15\% & 1.38\% & 11.57\% \\ \hline

\hline
\hline

\multicolumn{6}{|c|}{\textbf{InsightFace}} \\
\hline

Total & 2600 & 2526 & 9 & 3 & 45 \\ \hline

Percentage & 100\% & 97.15\% & 0.34\% & 0.11\% & 1.73\% \\ \hline

\end{tabular}

\caption{Results from the face recognition for FEI, using Adam, DeepFace, and InsightFace, respectively, from top to bottom. For Adam, the real person was correctly identified (as the first occurrence) in approximately 85\% of the images, while 116 people could not be identified within the Top 3 best distances. For DeepFace, the real person was correctly identified in approximately 64\% of the images, while 301 people could not be identified within the Top 3 best distances. Finally, for InsightFace, the real person was correctly identified in approximately 97\% of the images, while 45 people could not be identified within the Top 3 best distances.}
\label{tab:resultFEI}
\end{table}




\subsection{V-CFD + V-FEI}
\label{sec:resultsCFD-FEI}

This experiment follows a similar configuration with the previous ones (Sections~\ref{sec:resultsVCFD} and~\ref{sec:resultsVFEI}). The main difference is that this one uses both datasets at the same time, it means, we aim to identify the real faces from CFD Representatives and FEI Testing using the virtual faces from V-CFD and V-FEI, altogether. Table~\ref{tab:resultCFD-FEI} presents the results achieved. Concerning Adam, the real individual was correctly identified (as the top match) in approximately 84\% of the images, whereas 199 subjects (5.9\%) were not found within the top-3 closest matches. For DeepFace, the real individual was correctly identified (as the top match) in approximately 66\% of the images, whereas 409 subjects (12.13\%) were not found within the top-3 closest matches. Finally, for InsightFace, the real individual was correctly identified (as the top match) in approximately 94\% of the images, whereas 108 subjects (3.2\%) were not found within the top-3 closest matches. Once again, it might be important to remove from consideration images where faces could not be found at all. For Adam, 172 faces were not found, while 479 faces were not found for DeepFace, and 68 for InsightFace. If we remove those faces from the test, Adam correctly identifies (as the top match) 88.46\% of the images, while DeepFace score raises to  77.3\% and InsightFace to 96.66\%.

\begin{table}[htb]
\centering
\footnotesize
\begin{tabular}{|p{0.15\linewidth}|p{0.1\linewidth}|p{0.1\linewidth}|p{0.1\linewidth}|p{0.09\linewidth}|p{0.16\linewidth}|}
\hline
\textbf{} & \textbf{Images} & \textbf{First} & \textbf{Second} & \textbf{Third} & \textbf{No Top 3} \\ \hline

\multicolumn{6}{|c|}{\textbf{Adam}} \\
\hline

Total & 3370 & 2829 & 129 & 41 & 199 \\ \hline

Percentage & 100\% & 83.94\% & 3.82\% & 1.21\% & 5.9\% \\ \hline

\hline
\hline

\multicolumn{6}{|c|}{\textbf{DeepFace}} \\
\hline

Total & 3370 & 2235 & 178 & 74 & 409 \\ \hline

Percentage & 100\% & 66.32\% & 5.28\% & 2.19\% & 12.13\% \\ \hline

\hline
\hline

\multicolumn{6}{|c|}{\textbf{InsightFace}} \\
\hline

Total & 3370 & 3192 & 43 & 10 & 108 \\ \hline

Percentage & 100\% & 94.71\% & 1.27\% & 0.29\% & 3.2\% \\ \hline

\end{tabular}

\caption{Results from the face recognition for both CFD and FEI together, using Adam, DeepFace, and InsightFace, respectively, from top to bottom. For Adam, the real person was correctly identified (as the first occurrence) in approximately 84\% of the images, while 199 people could not be identified within the Top 3 best distances. For DeepFace, the real person was correctly identified in approximately 66\% of the images, while 409 people could not be identified within the Top 3 best distances. Finally, for InsightFace, the real person was correctly identified in approximately 94\% of the images, while 108 people could not be identified within the Top 3 best distances.}
\label{tab:resultCFD-FEI}
\end{table}




\subsection{Metrics}
\label{sec:resultsMetrics}

Besides checking the accuracy of the face recognition methods, we also measure the similarity between real and virtual faces. In order to do so, we use the virtual faces, from V-CFD and V-FEI, as well as their real counterparts. Based on the metrics used by~\cite{wang2024seeing}, we employ LPIPS~\citep{zhang2018unreasonable} and SSIM~\citep{wang2004image} to assess the similarity between real and virtual images. LPIPS stands for Learned Perceptual Image Patch Similarity and calculates the perceptual similarity between two images, while SSIM stands for Structural Similarity Index and aims to measure the structural difference, instead of raw pixel differences, between two images. Higher LPIPS (and lower SSIM) values represent a low similarity, which, as commented by~\cite{wang2024seeing}, indicates
a stronger ability of privacy protection.

Images can only be safely compared if they are of the same size. Therefore, before calculating LPIPS and SSIM, we first prepare the images for comparison. As commented in Section~\ref{sec:methodDatasets}, we generate the virtual faces using Deep-3D. Those virtual faces are created with a size of 256x256 pixels, while the real faces have larger sizes: CFD is comprised of images of size 2444x1718 pixels, while FEI has images of size 640x480 pixels. In fact, they are not only different in size, but in proportion as well: real faces are rectangular, while generated virtual faces are square. With this in mind, we first crop the real faces, removing parts of the image symmetrically from both sides to make it square (i.e., 1718x1718, 480x480); then, we resize the images to the same size of the virtual faces (i.e., 256x256). 

\begin{figure}[!htb]
  \centering
  \includegraphics[width=0.9\linewidth]{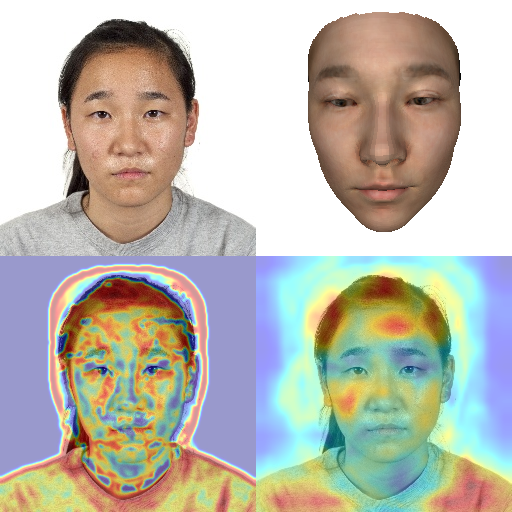}
  \caption{Example from CFD. Top-left shows a real face from the database, while top-right shows its respective virtual face. Bottom-left shows the SSIM map, while bottom-right shows the LPIPS map. In SSIM, eyes and nose can be seen in blue/purple tones, showing lower activation, while in LPIPS the face remains mostly blue/purple.}
  \label{fig:comparisonCFD}
\end{figure}

\begin{figure}[!htb]
  \centering
  \includegraphics[width=0.9\linewidth]{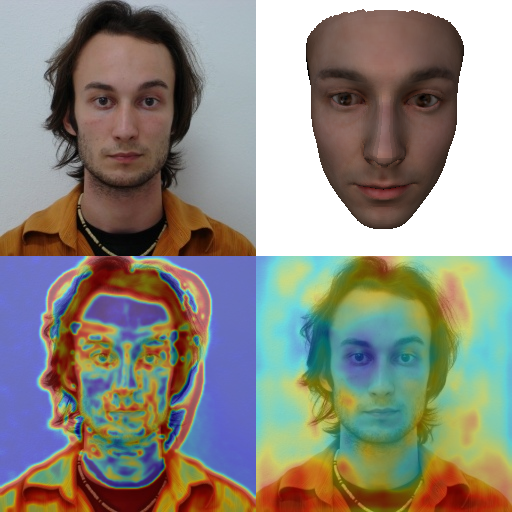}
  \caption{Example from FEI. Top-left shows a real face from the database, while top-right shows its respective virtual face. Bottom-left shows the SSIM map, while bottom-right shows the LPIPS map. Differences are more pronounced around the head and clothes. LPIPS map suggests a high degree of perceptual alignment (blue/purple) in the ocular and malar regions.}
  \label{fig:comparisonFEI}
\end{figure}

Table~\ref{tab:resultsMetrics} presents the results achieved by both metrics (LPIPS and SSIM) for the three tested cases: using only CFD (770) images, using only FEI (200) images, and using both of them together (970 images). The best values for LPIPS were achieved when using only the FEI database (0.545). SSIM values were pretty similar; although, the best values were computed when using only the CFD database (0.495). Additionally, Figures~\ref{fig:comparisonCFD} and~\ref{fig:comparisonFEI} shows an example for both CFD and FEI, respectively. In both images, top-left is the real face, top-right is the virtual face, bottom-left is the SSIM map, and bottom-right is the LPIPS map. 
SSIM heatmaps (bottom-left of both images) exhibit high-intensity activation (red/orange) across the peripheral regions. This can be attributed to the absence of non-facial elements (such as hair and clothing) in the virtual human generation. The metric correctly identifies these as significant structural losses, which is a desired outcome. The LPIPS heatmaps (bottom-right of both images) consistently show lower activation (blue/purple) within the identity-related facial regions, specifically eyes, nose, and mouth. Because LPIPS uses deep features from pre-trained convolutional neural networks, this low intensity suggests that the underlying semantic "identity" remains intact. This supports our goal of allowing face recognition tools to work while, at the same time, altering the visual imagery.

Focusing on the databases themselves, for CFD (Figure~\ref{fig:comparisonCFD}), the SSIM heatmap shows increased granularity in the cheek and forehead regions, reflecting the divergence between the high-frequency skin textures of the real subject and the optimized, smoother shaders of the virtual human. Despite this, identity-related facial regions, such as eyes and nose, can be seen in blue/purple tones, showing lower activation. LPIPS map shows few perceptual differences in the face, especially in the forehead and cheeks regions, while the rest of the face remains mostly blue/purple. It indicates that these textural changes do not significantly degrade the perceptual "identity" of the face, maintaining a stable baseline for face recognition tools. For FEI (Figure~\ref{fig:comparisonFEI}), similar results were observed. SSIM map presents increased responses in the hair and clothes of the person, which would be expected, since both were removed in the generated virtual face. The LPIPS map suggests a high degree of perceptual alignment in the ocular and malar regions.


\begin{table}[htb]
\centering
\footnotesize
\begin{tabular}{|p{0.2\linewidth}|p{0.2\linewidth}|p{0.2\linewidth}|p{0.2\linewidth}|}
\hline
\textbf{} & \textbf{Images} & \textbf{LPIPS~$\uparrow$} & \textbf{SSIM~$\downarrow$} \\ \hline

\textbf{CFD Only} & 770 & 0.457 & \textbf{0.495} \\ \hline
\textbf{FEI Only} & 200 & \textbf{0.545} & 0.498 \\ \hline
\textbf{Both} & 970 & 0.475 & 0.496 \\ \hline

\end{tabular}

\caption{Results from LPIPS and SSIM for CFD only, FEI only, and both, respectively, from top to bottom. Best values for LPIPS were achieved with FEI Only (0.545), while best values for SSIM (although all similar) were achieved by CFD Only (0.495).}
\label{tab:resultsMetrics}
\end{table}











\section{Final Considerations}
\label{sec:finals}

This work extended a previous work~\citep{knob2025replacing} in face de-identification which proposes using virtual humans as digital representatives of people. Building upon their framework, the main contributions of this work include the addition of another facial database (namely FEI) in the tests, the inclusion of two more face recognition tools (namely DeepFace and InsightFace), 
the addition of structural and perceptual metrics for comparison between images (namely SSIM and LPIPS),
and a dataset of generated virtual faces, made available for use in future researches.

The results achieved for face recognition follow a similar trend as the work of~\cite{knob2025replacing}, where Adam was able to correctly identify about 95\% of people from CFD. In the same database, DeepFace correctly identified about 93\% of people, while InsightFace reached about 91\%. When using FEI database, DeepFace presented more difficulties, being able to correctly identify about 64\% of people. Adam and, especially, InsightFace had a better performance: Adam reached about 85\%, and InsightFace about 97\%. Additionally, we also presented results for two image comparison metrics: LPIPS and SSIM. Altogether, the results achieved reinforce the potential of using virtual human faces as digital representatives of people, while also enforcing privacy.

One limitation, and possible future work, is the level of realism of the virtual faces. Although the masks generated by Deep3D present good quality, they are not as realistic as recent technologies for virtual humans, such as MetaHuman. To the best of our knowledge, we still lack an automated framework which can translate from real photos to MetaHuman avatars. As the results from~\cite{knob2025replacing} suggest, more realistic avatars could potentially wield more accurate results in facial recognition tasks, since Adam was able to correctly identify all 8 MetaHuman avatars of their work. Another interesting venue of work is to ensure that the generation of virtual representatives does not propagate, or even generate, possible bias in the original data.

\section*{Declarations}

\begin{acknowledgements}
Conselho Nacional de Desenvolvimento Científico e Tecnológico - Brazil (CNPq) and National Institute of Science and Technology in Simulation and Monitoring for Individual Assistance in Extreme Climate Events (INCT SIMAI).
\end{acknowledgements}

\begin{funding}
This study was partly financed by the Conselho Nacional de Desenvolvimento Científico e Tecnológico - Brazil (CNPq) and by Conselho Nacional de Desenvolvimento Científico e Tecnológico - Brazil (INCT SIMAI, CNPq \#408330/2024-4).
\end{funding}

\begin{contributions}
All authors contributed equally to this work.
\end{contributions}

\begin{interests}
The authors declare that they have no competing interests.
\end{interests}

\begin{materials}
\href{https://drive.google.com/file/d/1zjnuFpRoOMnpN2QBmPeUjXHIgXUU2g2b/view?usp=sharing}{CFD and FEI virtual faces}
\end{materials}

\bibliographystyle{apalike-sol}
\bibliography{refs}

\end{document}